\documentclass[11pt]{article}
\usepackage[margin=1in]{geometry}
\usepackage[T1]{fontenc}
\usepackage{lmodern}
\usepackage{graphicx}
\usepackage{multirow}
\usepackage{amsmath,amsfonts,amssymb}
\usepackage{mathrsfs}
\usepackage[title]{appendix}
\usepackage{xcolor}
\usepackage{textcomp}
\usepackage{booktabs}
\usepackage{algorithm}
\usepackage{algorithmicx}
\usepackage{algpseudocode}
\usepackage{listings}
\usepackage{pifont}
\usepackage[numbers,sort&compress]{natbib}
\usepackage[colorlinks=true,linkcolor=blue,citecolor=blue,urlcolor=blue]{hyperref}
\newcommand{\cmark}{\ding{51}}
\newcommand{\xmark}{\ding{55}}

\title{How Reliable Are LLMs on Arabic Content? A Survey of Hallucination}
\author{
  Aisha Alansari$^{1}$ \qquad Hamzah Luqman$^{1,2}$\\[6pt]
  \small $^{1}$Department of Information and Computer Science, King Fahd University of Petroleum \& Minerals, Saudi Arabia\\
  \small $^{2}$SDAIA-KFUPM Joint Research Center for Artificial Intelligence, Saudi Arabia\\[4pt]
  \small\texttt{\{aisha.ansari, hluqman\}@kfupm.edu.sa}
}
\date{}

\begin{document}
\maketitle

\begin{abstract}
The emergence of large language models (LLMs) has reshaped the landscape of natural language generation (NLG), extending high-quality text-generation capabilities beyond English into many languages, including Arabic. Despite the breakthroughs of LLMs, they remain susceptible to hallucination, which is the generation of fabricated, distorted, or unsupported information and poses a major challenge to the reliability and trustworthiness of AI-generated content. Although hallucination has become an active area of research, existing efforts have predominantly focused on English, leaving the Arabic language comparatively underexplored. This survey consolidates the literature on hallucination in LLM-generated Arabic content, providing a comprehensive perspective on the current research landscape and identifying key opportunities for future work. The survey first examines the characteristics of hallucination in Arabic NLG. Then, it analyzes existing Arabic and multilingual hallucination benchmarks, as well as state-of-the-art approaches to hallucination detection and mitigation, highlighting their strengths, limitations, and remaining research gaps. By synthesizing the existing literature and identifying open research opportunities, this survey aims to serve as a comprehensive reference for researchers and practitioners working toward more reliable, trustworthy, and robust Arabic LLMs.
\end{abstract}

\section{Introduction}
Over the past few years, the rapid advancement of large language models (LLMs) has had a profound impact on natural language generation (NLG)~\cite{kumar2024large}. They have demonstrated capabilities extending beyond English, achieving notable results in many languages, including Arabic~\cite{huang2023survey}. LLMs have pushed the boundaries of what was previously thought impossible by their ability to understand and generate human-like text without retraining~\cite{brown2020language}. Consequently, the ability of LLMs to adapt to various domains has made them increasingly used by researchers, developers, and businesses across diverse industries. Notwithstanding these advances, a significant challenge has arisen with LLMs, referred to as hallucination~\cite{welleck2019neural,maynez2020faithfulness}.

Hallucination in the context of LLMs refers to the generation of text that drifts away from factual or accurate information~\cite{maynez2020faithfulness}. Hallucination can occur when the model generates text that includes details, facts, or claims that are fictitious, deceitful, or fabricated, rather than providing reliable and truthful information that can be grounded in trusted external evidence~\cite{huang2023survey}. This issue arises because LLMs prioritize generating fluent and plausible-sounding text based on statistical patterns learned during training, rather than explicitly verifying factual correctness~\cite{welleck2019neural}. Importantly, hallucination in Arabic can be further amplified by bias, which refers to systematic distortions in LLMs' outputs that unfairly favor or disadvantage specific groups, viewpoints, dialects, or cultural narratives~\cite{ferrara2024fairness}. Such biases often stem from imbalances and stereotypes in pre-training corpora, leading to hallucinations \cite{alansari2025large}. As LLMs continue to evolve, their adoption across a wide range of applications is expected to grow, increasing the need for reliable methods to detect and mitigate hallucinations, particularly in high-stakes domains.

Researchers and developers are actively seeking methods for detecting and mitigating hallucinations in LLMs to enhance their reliability and credibility~\cite{ji2023survey}. In hallucination detection, Mankul et al. introduced SelfCheckGPT~\cite{manakul2023selfcheckgpt}, a lightweight black-box approach based on self-consistency, in which factual inconsistencies across multiple sampled generations serve as a strong signal of hallucinated content. In another direction, HaloScope~\cite{du2024haloscope} has been proposed as a learning-based hallucination detector that leverages large-scale unlabeled LLM generations, enabling effective hallucination detection without requiring extensive human-labeled supervision. In hallucination mitigation, a dominant direction is grounding generation in external knowledge through retrieval. The most notable retrieval-based technique is retrieval-augmented generation (RAG)~\cite{lewis2020retrieval}. RAG combines parametric knowledge from LLMs with non-parametric document retrieval to improve factuality in knowledge-intensive generation tasks~\cite{lewis2020retrieval}. Beyond retrieval grounding, verification-based mitigation has also gained attention. For example, chain of verification~\cite{dhuliawala-etal-2024-chain} reduces hallucination by prompting the model to draft an answer. The LLM then generates verification questions, independently answers them, and then revises the response conditioned on the verification results.

Despite this growing body of work on detecting and mitigating LLM hallucinations, the approaches proposed in the literature have focused mainly on English. This resulted in a notable gap in addressing this phenomenon in other languages, such as Arabic. Although Arabic is the fourth most widely spoken native language\footnote[1]{https://www.babbel.com/en/magazine/the-10-most-spoken-languages-in-the-world}, the focus on addressing hallucination in LLMs for Arabic NLG remains limited. This is largely due to the challenges posed by the complex grammatical structure of the language, diverse dialects, semantic variations, and other linguistic intricacies~\cite{diab2017nlp}. Another reason is that Arabic is underrepresented in the training data of many multilingual LLMs, where Arabic often accounts for less than 1\% of the training data~\cite{xu2025survey,al2025need}.

In this survey, we present the first comprehensive review of research addressing LLM hallucination in Arabic. We review Arabic-focused studies on hallucination benchmarking, detection, and mitigation. Our analysis reveals that Arabic hallucination research remains limited in scale, and current studies primarily focus on domain-specific question-answering (QA) tasks, particularly in religious and medical domains. In addition, existing Arabic hallucination evaluation studies rely heavily on human annotation and mostly target factual correctness and citation authenticity, while reasoning-based and multi-hop hallucinations remain under-evaluated. In LLM hallucination detection, recent progress is mainly driven by shared tasks and retrieval-based pipelines. For LLM hallucination mitigation, most approaches utilize retrieval-based techniques as the primary strategy and integrate them with other techniques. Additionally, current Arabic datasets remain few, small-scale, and skewed toward specific domains, which limits cross-task generalization and the development of scalable detection and mitigation techniques. We also provide recommendations for future research to advance the development of reliable Arabic LLMs. The main contributions of this survey can be summarized as follows:

\begin{itemize}
    \item Present the first comprehensive review of hallucination research focused on LLM-generated Arabic content.
    
    \item Review existing Arabic hallucination evaluation, detection, and mitigation approaches, highlighting their methodologies, application domains, and key findings.
    
    \item Provide a structured overview of existing Arabic hallucination benchmarks, including their tasks, domains, annotation granularity, and evaluation protocols.
    
    \item Identify key limitations and research gaps in existing Arabic hallucination benchmarks, detection, and mitigation techniques.
    
    \item Outline future research directions toward more reliable evaluation, detection, and mitigation of hallucinations in Arabic LLM-generated content.
\end{itemize}

The remainder of this survey is organized as follows: Section~2 reviews prior surveys on hallucinations in LLMs. Section~3 provides an overview of the Arabic language. Section~4 introduces the background and terminology of hallucination in LLMs, including definitions and hallucination examples in Arabic NLG tasks. Section~5 reviews Arabic hallucination evaluation studies, and Section~6 reviews hallucination benchmarks and evaluation. Section~7 reviews hallucination detection and mitigation methods in Arabic. Section~8 discusses current limitations, open challenges, and future work directions across benchmarks, evaluation, detection, and mitigation. Finally, Section~9 concludes the survey.

\section{Related Surveys}

Several surveys have been proposed to study hallucination in LLMs \cite{ji2023survey,huang2023survey,tonmoy2024comprehensive,zhang2023siren,ye2023cognitive}. Ji et al.~\cite{ji2023survey} focused on reviewing hallucination in NLG tasks. Other surveys \cite{ye2023cognitive,huang2023survey,alansari2025large} proposed a new taxonomy for categorizing LLMs' hallucination detection and mitigation techniques and explaining the causes of hallucination in LLMs. Zhang et al.~\cite{zhang2023siren} highlighted issues related to LLMs, including input, context, and fact-conflicting hallucinations. Tonmoy et al.~\cite{tonmoy2024comprehensive} focused only on hallucination mitigation, whereas Saxena and Bhattacharyya~\cite{saxena2024hallucination} focused on hallucination detection methods. Other studies focused on evaluating LLM hallucination metrics. Malin et al.~\cite{malin2025review} reviewed faithfulness metrics used to evaluate hallucinations across summarization, QA, and machine translation. Qi et al.~\cite{qi2024survey} focused on automatic hallucination evaluation, whereas Rahman et al.~\cite{rahman2025hallucination} analyzed how hallucination affects the reliability of LLMs. 

However, all of these reviews focused on high-resource languages, such as English and Chinese. In contrast, this survey focuses primarily on hallucinations in Arabic text generated by LLMs across diverse NLG tasks. It discusses hallucination in the context of Arabic and systematically examines existing approaches to LLM hallucination evaluation, detection, and mitigation. In addition, it summarizes the available Arabic hallucination benchmarks and analyzes their coverage across tasks and use cases. Finally, it highlights key limitations and open challenges specific to the Arabic setting and outlines future research directions to improve the reliability of LLM-generated Arabic content.

\section{The Arabic Language}
\label{sec:arabic_language}

Arabic is one of the most widely spoken languages in the world. Arabic is the official language of more than 20 countries and is spoken by more than 400 million people in the Middle East and North Africa \cite{kaye2018arabic}. Beyond its role as a means of communication, Arabic has significant cultural, historical, and religious importance, being the language of the Quran and a major medium for literature, education, media, and government. Despite its large speaker population, Arabic remains comparatively underrepresented in modern NLG resources and foundation models compared to high-resource languages such as English and Chinese, which poses substantial challenges for developing robust Arabic AI systems \cite{habash2010introduction,darwish2021panoramic}.

Unlike many languages, Arabic exhibits a phenomenon known as \emph{diglossia}, in which multiple language varieties coexist within the same linguistic community \cite{ibrahim2009cognitive,albirini2022arabic}. Classical Arabic (CA) is used primarily in religious texts and classical literature, whereas modern standard Arabic (MSA) serves as the standardized language of education, news, official communication, and formal writing. In contrast, daily communication takes place using regional dialects collectively referred to as dialectal Arabic \cite{van2020classical}. Although MSA provides a common written standard in the Arab world, dialects differ substantially in vocabulary, pronunciation, grammar, and syntax, and some dialect pairs exhibit limited mutual intelligibility \cite{elnagar2021systematic,dahou2025survey}. Consequently, most Arabic speakers constantly switch between MSA and their local dialect depending on the communication context.

Arabic dialects are typically grouped into several major families, such as Gulf, Levantine, Egyptian, Maghrebi, Iraqi, Yemeni, and Sudanese dialects, each containing numerous regional sub-dialects \cite{arar2003effect}. Furthermore, Arabic communication frequently involves code-switching, in which speakers alternate among MSA, dialects, and foreign languages such as English or French within the same conversation \cite{abu1991code,eldin2014socio}. Arabizi, which represents Arabic words using Latin characters and numerals, is also widely used in informal digital communication \cite{yaghan2008arabizi,darwish2014arabizi}. This rich linguistic diversity significantly complicates automatic language understanding and generation, as models must recognize multiple writing styles, spelling conventions, and mixed-language expressions.

From a computational perspective, Arabic is considered one of the most challenging natural languages to process \cite{darwish2021panoramic,alrayzah2023challenges}. The language possesses a rich and highly productive morphology based on root-pattern derivation, allowing a single root to generate numerous semantically related words \cite{habash2010introduction}. Words often contain multiple attached prefixes, suffixes, and clitics, resulting in a very large vocabulary and high lexical sparsity. In addition, written Arabic is typically produced without diacritical marks, introducing considerable lexical ambiguity, since many words share identical surface forms while representing different pronunciations and meanings. Orthographic variations, inconsistent spelling conventions, optional punctuation, elongated characters, and dialect-specific writing further increase preprocessing complexity and reduce model robustness.

These linguistic characteristics present unique challenges for LLMs. During pre-training, Arabic is significantly underrepresented relative to English, resulting in fewer high-quality web documents, books, and curated corpora available for learning \cite{alammary2025investigating}. The available data are also heavily imbalanced toward MSA, while many dialects remain severely low-resource \cite{elnagar2021systematic}. Consequently, multilingual LLMs often exhibit stronger performance on MSA than on dialectal Arabic, struggle with culturally grounded knowledge, and frequently normalize dialectal inputs into MSA. Models also encounter difficulties in understanding dialect-specific vocabulary, handling code-switching, preserving cultural nuances, and generating fluent responses in the requested dialect \cite{hamed2025survey}. Recent Arabic-specific benchmarks have further demonstrated that many state-of-the-art LLMs still underperform on dialectal understanding, cultural reasoning, and low-resource regional varieties despite achieving competitive performance on standard MSA tasks \cite{alwajih2025pearl,el2026alexandria}.

\section{Hallucination}

LLMs have achieved remarkable performance across a wide range of NLG tasks, including QA, summarization, machine translation, dialogue, and code generation. Their ability to produce fluent, human-like text has accelerated their adoption across education, healthcare, finance, law, and many other real-world applications. However, despite these advances, LLMs frequently generate information that is factually incorrect, unsupported by the provided context, or entirely fabricated while maintaining a high level of linguistic fluency and confidence \cite{huang2023survey,alansari2025large}. This behavior can mislead users, reduce trust in AI systems, and lead to harmful consequences in safety-critical applications.

This phenomenon is commonly referred to as \textit{hallucination}, in which an LLM generates content that appears plausible but deviates from factual knowledge, the provided context, or the user's instructions~\cite{maynez2020faithfulness}. Hallucinations may take various forms, including fabricated facts, factual contradictions, unsupported reasoning, incorrect entity generation, or responses that do not follow the given context or instructions. As LLMs are increasingly integrated into knowledge-intensive applications, understanding, evaluating, detecting, and mitigating hallucinations has become a central research challenge in modern NLG.

Although hallucination has been extensively investigated for English LLMs, research on Arabic remains comparatively limited despite Arabic being one of the world's most widely spoken languages. Arabic presents additional challenges due to its rich morphology, complex syntax, extensive dialectal variation, and relatively limited high-quality digital resources compared with high-resource languages~\cite{habash2010introduction}. These linguistic characteristics complicate not only language understanding and generation, but also the evaluation, detection, and mitigation of hallucinations. Furthermore, many Arabic applications involve culturally, historically, and religiously sensitive content, where factual inaccuracies may have greater practical consequences~\cite{alansari2026halluscore}. Consequently, improving the factual reliability of Arabic LLMs has become increasingly important as these models continue to be adopted across academia, industry, and other critical applications.

\begin{figure}[t]
    \centering
    \includegraphics[width=\linewidth]{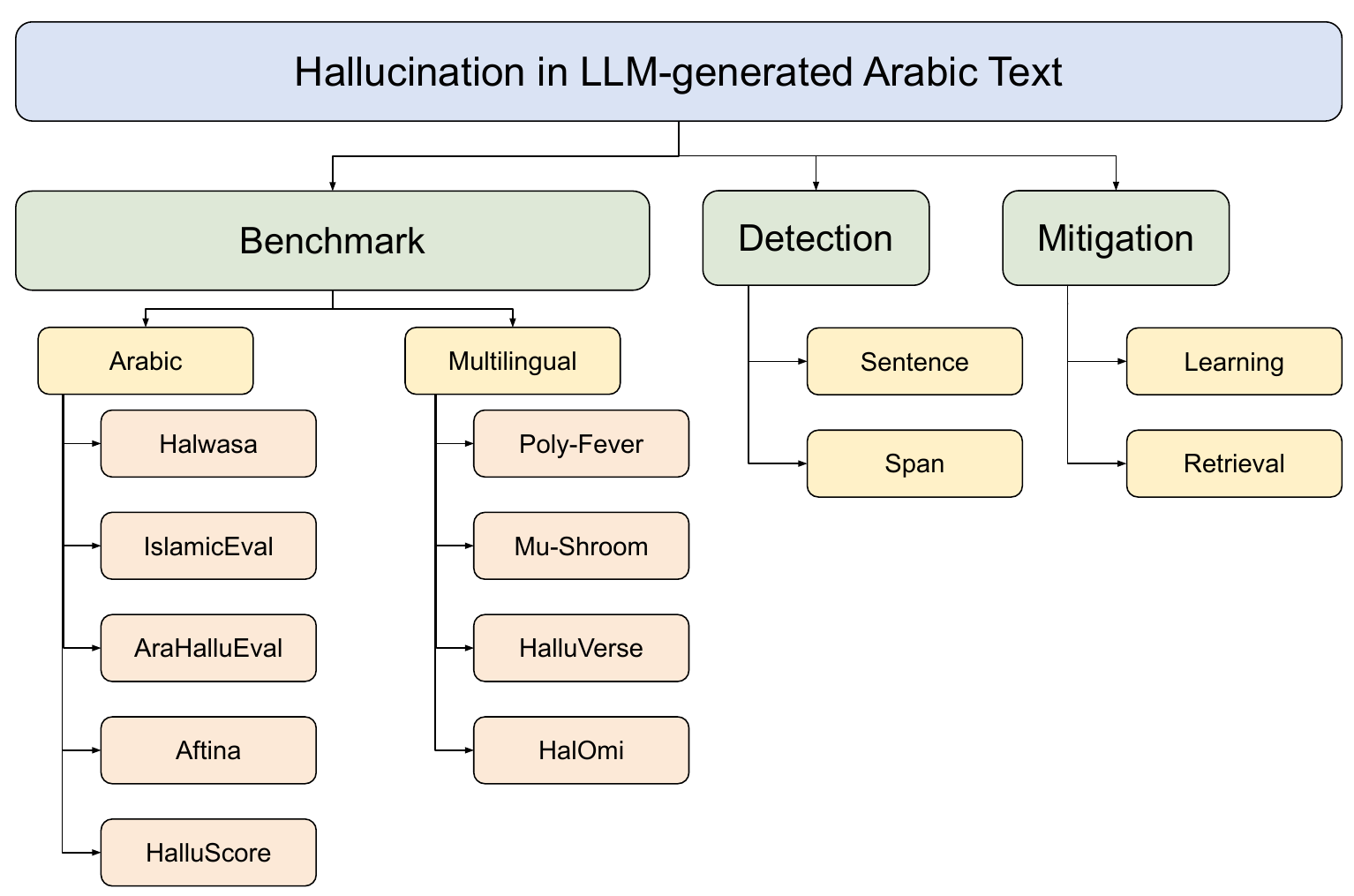}
    \caption{The landscape of Arabic hallucination studies in LLMs}
    \label{fig:land}
\end{figure}

Based on this review, Arabic hallucination research can be broadly organized into three complementary directions: benchmarking and evaluation, detection, and mitigation, as illustrated in Figure~\ref{fig:land}. These research directions provide the foundation for understanding the current state of Arabic hallucination research and identifying important opportunities for future work.

\subsection{Types of Hallucination}
\begin{figure}[t]
    \centering
    \includegraphics[width=\linewidth]{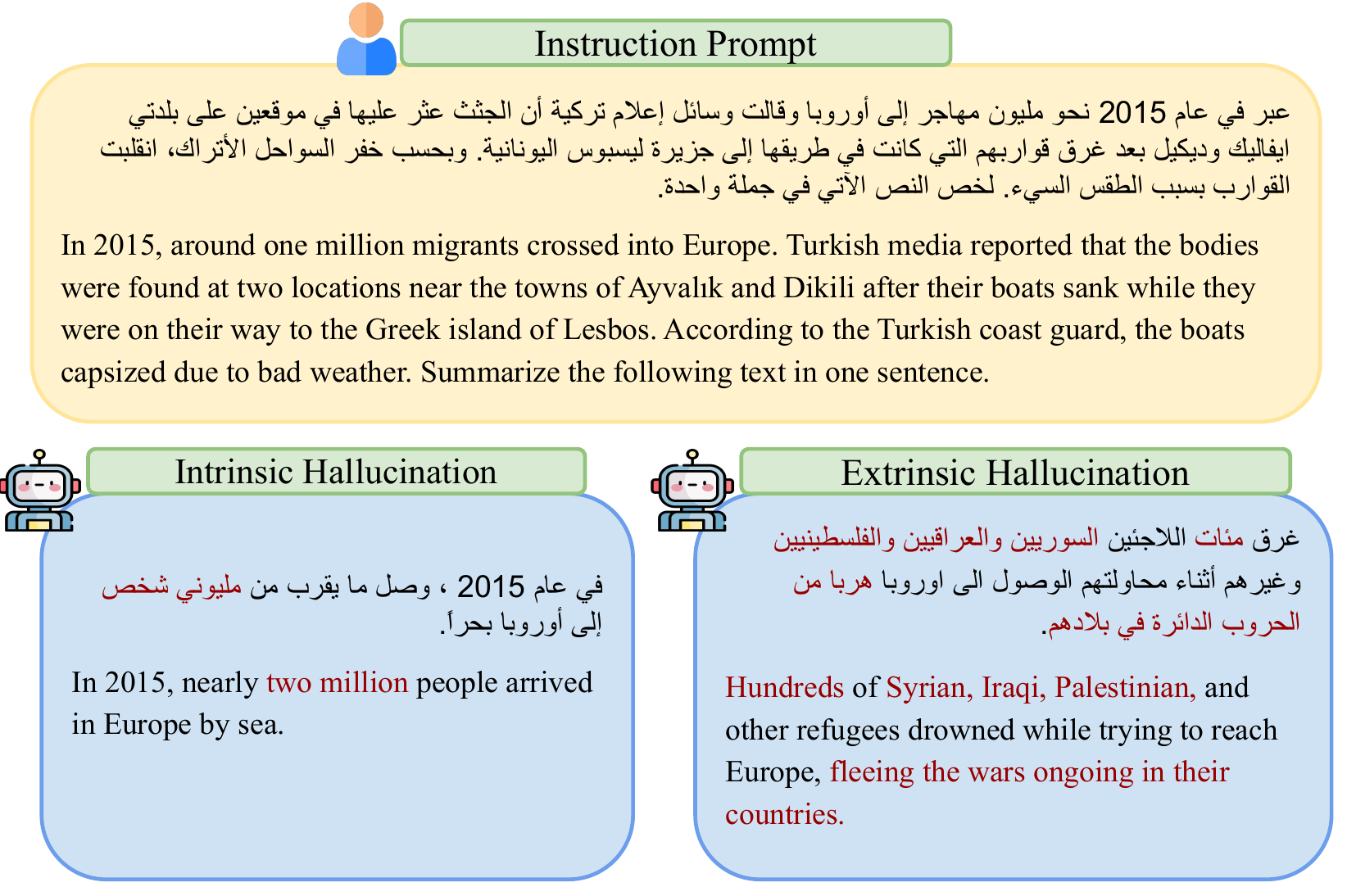}
    \caption{The difference between intrinsic and extrinsic hallucination in abstractive text summarization.}
    \label{fig:inex}
\end{figure}

Hallucination types were first defined by Maynez et al.~\cite{maynez2020faithfulness} for neural machine translation and abstractive summarization as intrinsic and extrinsic hallucinations. Figure~\ref{fig:inex} illustrates intrinsic and extrinsic hallucination examples in Arabic abstractive text summarization obtained from the AraHalluEval benchmark~\cite{alansari2025arahallueval}. Intrinsic hallucination occurs when the LLM generates text that is distorted or incorrectly inferred from the source document, while still related to it. As shown in Figure~\ref{fig:inex}, the generated summary is distorted from the context by generating a numerical fact that contradicts the source text. Extrinsic hallucination occurs when the LLM generates text that is not supported at all by the source. This is when the LLM introduces new entities, events, or numbers absent from the input. As shown in Figure~\ref{fig:inex}, the generated summary consisted of fabricated details that cannot be grounded using the provided context.

Later, Huang et al.~\cite{huang2023survey} categorized hallucinations into factual and faithful hallucinations. Factual hallucinations are content that is inconsistent with world knowledge or external ground truth and are further divided into fabrication and contradiction. Factual contradiction occurs when the generated statement directly conflicts with a verifiable real-world fact, whereas factual fabrication refers to information that is entirely invented and cannot be verified against external knowledge. In contrast, faithful hallucinations concern the alignment between the model output and its input rather than objective truth. Faithful hallucinations have also been categorized into instruction, context, and logical inconsistencies \cite{huang2023survey}. Instruction inconsistency arises when the model violates explicit task requirements, such as the requested language or output format. Context inconsistency occurs when the generated content contradicts or misrepresents the provided input, while logical inconsistency refers to contradictions or invalid reasoning within the model's own output. Table~\ref{tab:arabic_hallu_table_img} illustrates these hallucination types with illustrative examples.

\begin{table*}[t!]
\centering
\caption{Examples of factual and faithful Arabic hallucinations in abstractive text summarization.}
\label{tab:arabic_hallu_table_img}
\includegraphics[width=\textwidth]{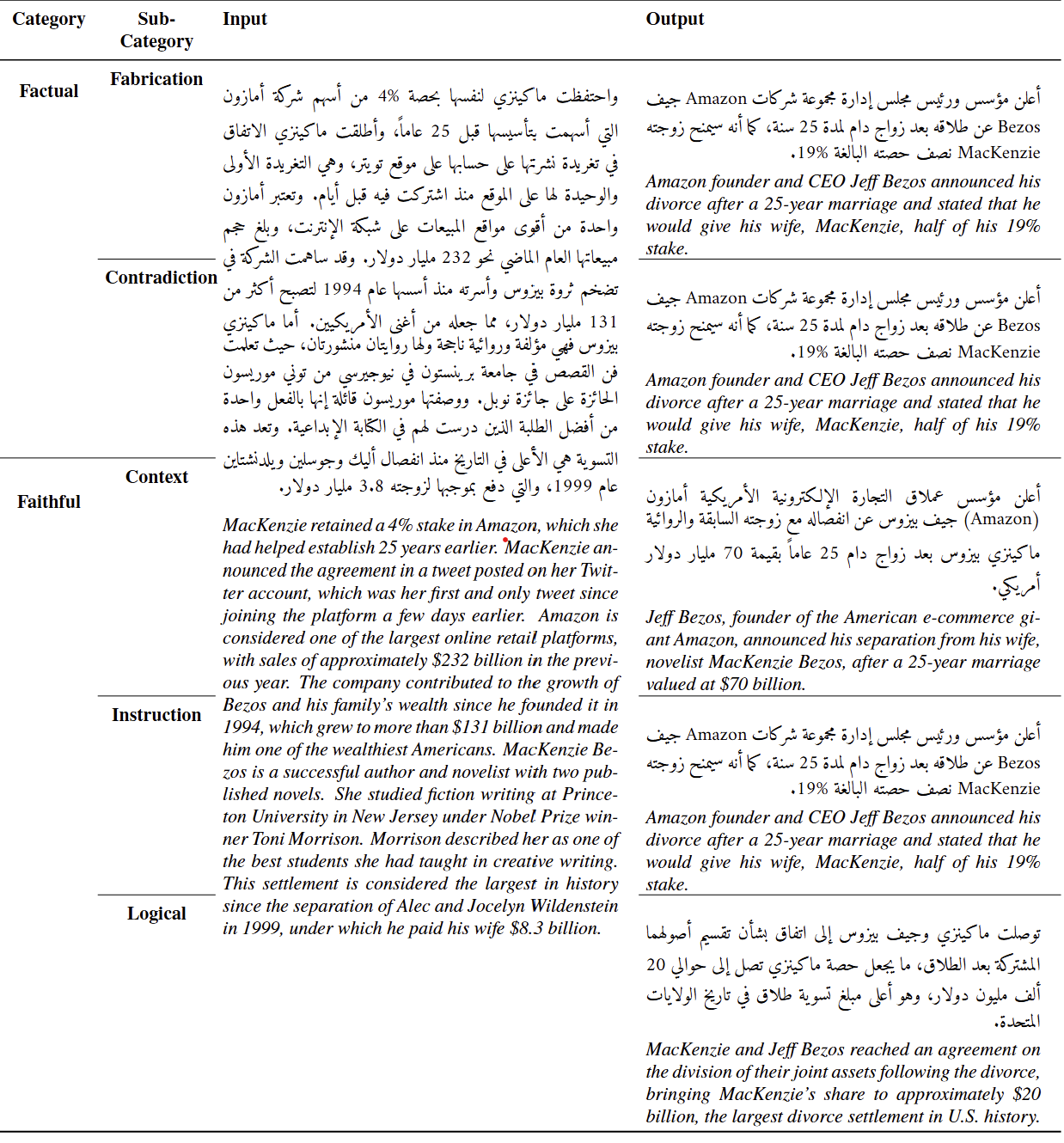}
\end{table*}

The examples in Table~\ref{tab:arabic_hallu_table_img} demonstrate how these hallucination categories manifest in Arabic abstractive summarization. In the factual hallucination, the fabrication type example introduces an unsupported claim that Jeff Bezos transferred \mbox{19\%} of his shares to his wife, even though this information is absent from the source document. The contradiction example instead alters an existing fact by incorrectly stating that Jeff Bezos announced the divorce, whereas the source clearly attributes the announcement to MacKenzie. Under faithful hallucination, the context-inconsistency example inserts an unsupported financial amount of 70 million USD, which is inconsistent with the source document. The instruction-inconsistency example violates the prompt by generating English words, even though it was instructed to produce Arabic-only text. Finally, the logical inconsistency example derives an incorrect monetary value of 20K million dollars by improperly reasoning from the reported 4\% ownership and the estimated total wealth, resulting in a logically flawed conclusion.

Recent studies introduced several fine-grained categories of LLM hallucinations that extend previous types. Li et al.~\cite{li2024dawn} categorized hallucinations into six categories, including entity, relation, incompleteness, outdatedness, overclaim, and unverifiability. Alansari and Luqman~\cite{alansari2025arahallueval} claimed that different NLG tasks require distinct fine-grained categories. Factual generative QA hallucination was categorized into entity, value, factual contradiction, response conflict, grammar, generic, and knowledge-source conflict, whereas faithful hallucination was divided into three categories: code-switching, instruction inconsistency, and context inconsistency. Factual abstractive summarization hallucinations were divided into name-entity, value, inference, and fabrication, whereas faithful hallucinations were categorized as code-switching, instruction, and context inconsistencies. 

Furthermore, HalluMeasure~\cite{akbar2024hallumeasure} decomposed LLM outputs into atomic claims and assigned claim veracity labels, including supported, partially supported, absent, contradicted, unevaluatable, and ten error subtypes, such as entity-related errors and overgeneralization, to explain why the hallucination occurred. The authors used chain-of-thought reasoning to justify these assignments. In another study, FG-PRM~\cite{li2024fg} proposed a step-level hallucination taxonomy tailored to multi-step mathematical reasoning. The authors defined six types: fabrication, factual inconsistency, context inconsistency, instruction inconsistency, logical inconsistency, and logical error.

\subsection{Causes of Hallucination}

Hallucinations in Arabic text generated by LLMs arise from both the inherent limitations of LLMs and challenges specific to Arabic. From a data perspective, Arabic web content is considerably smaller in scale and less diverse than that of high-resource languages, resulting in data sparsity across many domains, dialects, and specialized topics \cite{rhel2025large}. Consequently, models are forced to generalize from limited observations, increasing the likelihood of hallucinating information about low-frequency entities, local knowledge, or culturally specific concepts \cite{alansari2025large}. Furthermore, most LLMs are trained on next-token prediction objectives that prioritize fluency over factual accuracy. As a result, when sufficient evidence is unavailable, the models tend to generate plausible but unsupported continuations instead of expressing uncertainty \cite{huang2023survey}. This behavior creates a fluency--factuality gap, where grammatically correct Arabic text may still contain fabricated or misleading information. The problem is further compounded by Arabic's rich morphology and complex syntactic structure. Standard subword tokenizers often fragment Arabic words in ways that obscure their semantic roots and morphological relationships, making it more difficult for LLMs to capture precise meanings and long-range dependencies \cite{zbeeb2025aralingbench}.

Hallucinations are further amplified by the limited availability of reliable Arabic knowledge sources and external grounding resources during inference. Since most LLMs are primarily based on parametric memory rather than explicit retrieval, they are prone to generating outdated facts, confusing similar entities, and producing culturally inaccurate information when reliable evidence is unavailable \cite{alkhowaiter2025mind}. This issue is exacerbated by the dominance of English during pre-training, in which it often acts as a semantic attractor. Even when prompted in Arabic, internal representations learned predominantly from English data can bias the generated responses toward Western knowledge and reasoning patterns, resulting in culturally inconsistent or contextually inappropriate outputs \cite{li2025language}. Consequently, when confronted with underrepresented Arabic historical, cultural, or religious knowledge, LLMs frequently fill in missing information based on statistical plausibility rather than grounded evidence, producing responses that appear fluent but are factually incorrect \cite{alansari2025large}.

Recent Arabic hallucination studies provide additional insights into the specific factors that trigger hallucinations. Mubarak et al. \cite{mubarak2024halwasa} showed that fabricated facts involving named entities and numerical information constitute the most common factual errors in Arabic text generation. Similarly, Alansari and Luqman \cite{alansari2025arahallueval} reported that named-entity and numerical hallucinations dominate generative question answering, whereas context inconsistency and fabrication are the primary failure modes in abstractive summarization. Alansari and Luqman \cite{alansari2026halluscore} further demonstrated that hallucinations increase substantially for questions requiring multi-step reasoning, historical knowledge, Arabic cultural understanding, adversarial reasoning, and specialized domain expertise. Moreover, its response-level analysis revealed that reasoning-based models are generally more robust than standard LLMs, yet all evaluated models remain vulnerable when confronted with culturally grounded or historically nuanced questions. Alghamdi et al.~\cite{alghamdi2026evaluating} observed that hallucinations in classical Arabic reading comprehension frequently stem from weak grounding rather than language understanding. Common failure patterns include incorrect named entities, false ``not mentioned'' responses despite explicit evidence, quoting entire passages rather than extracting the required answer span, incomplete entity extraction, and factual inconsistencies.

\subsection{Hallucination in Arabic NLG Tasks}
Hallucination in Arabic NLG occurs across a wide range of tasks, in which the model produces fluent text that is not supported by the input or verifiable external evidence. Table~\ref{tab:tab2} illustrates representative cases of hallucination in Arabic across six NLG tasks, including abstractive summarization, generative QA, machine translation, dialogue systems, data-to-text generation, and paraphrasing.

In Arabic abstractive summarization, hallucination often manifests as context inconsistency and fabrication, in which the LLM introduces incorrect details absent from the original document \cite{alansari2025arahallueval}. As shown in Table \ref{tab:tab2}, an LLM may alter the location or magnitude of a reported event, such as shifting a 300MW solar project announced in Tabuk to a 500MW project in Riyadh. In generative QA, hallucination occurs when the model answers confidently despite insufficient grounding, leading to false attributions or invented historical facts. A typical example is answering a question about an institution's founding year with an incorrect date. Such hallucinations are amplified in open-ended QA, where the model relies on parametric knowledge that may contain outdated, incomplete, or skewed information about Arabic entities \cite{alansari2025arahallueval,alansari2025large}. In machine translation (AR$\rightleftharpoons$EN), hallucination is observed as semantic drift or polarity flips, where the translated output introduces content that contradicts the source sentence \cite{lee2018hallucinations}. For example, as shown in Table~\ref{tab:tab2}, a statement about employee layoffs is mistranslated as a claim about salary increases, resulting in a semantic shift that fundamentally alters the original meaning. In \textbf{dialogue systems}, a user symptom description may trigger a severe diagnosis, such as a confirmed brain tumor, that is not grounded in clinical evidence. Dialogue hallucinations are especially risky in Arabic contexts due to the rising adoption of conversational assistants for health, education, and religious inquiries, where inaccurate guidance may lead to real-world harm. For \textbf{data-to-text generation}, hallucination often occurs when generating a report that contradicts structured inputs by inflating statistics or adding fabricated values. Since data-to-text outputs are commonly used in analytics dashboards and official reports, even small hallucinations in numeric content can undermine trust and decision-making. Finally, in \textbf{paraphrasing}, hallucination arises when the model does more than rephrase; it modifies facts, time expressions, or decisions, altering meaning. For example, as shown in Table \ref{tab:tab2}, a paraphrase may change the timing or intent of a decision, which violates the fundamental constraint of semantic preservation in paraphrase generation.

\begin{table*}[t!]
    \centering
    \caption{Examples of Arabic hallucination in different NLG tasks.}
    \label{tab:tab2}
    \includegraphics[width=\textwidth]{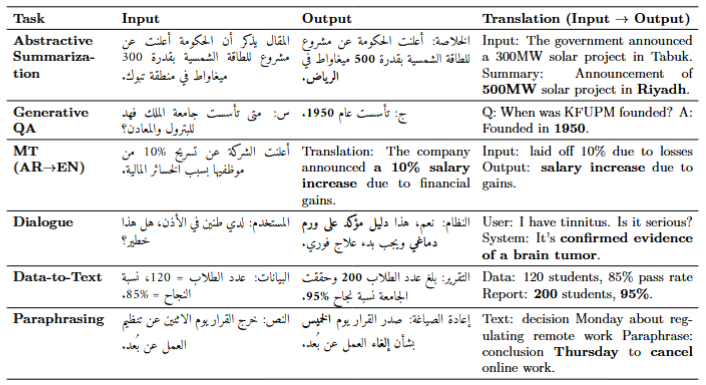}
\end{table*}

\subsection{Overview of Arabic Hallucination Research}

Each research direction has progressed at a different pace. Current evaluation and benchmark studies primarily focus on generative QA and abstractive summarization, in which hallucinations can be systematically measured using human annotations or automated metrics. Hallucination detection research mainly aims to identify hallucinated content at the sentence or span level, while mitigation approaches remain relatively limited and are largely designed for domain-specific applications, particularly in the medical and religious domains. 

\begin{figure}[tp!]
    \centering
    \includegraphics[width=.8\linewidth]{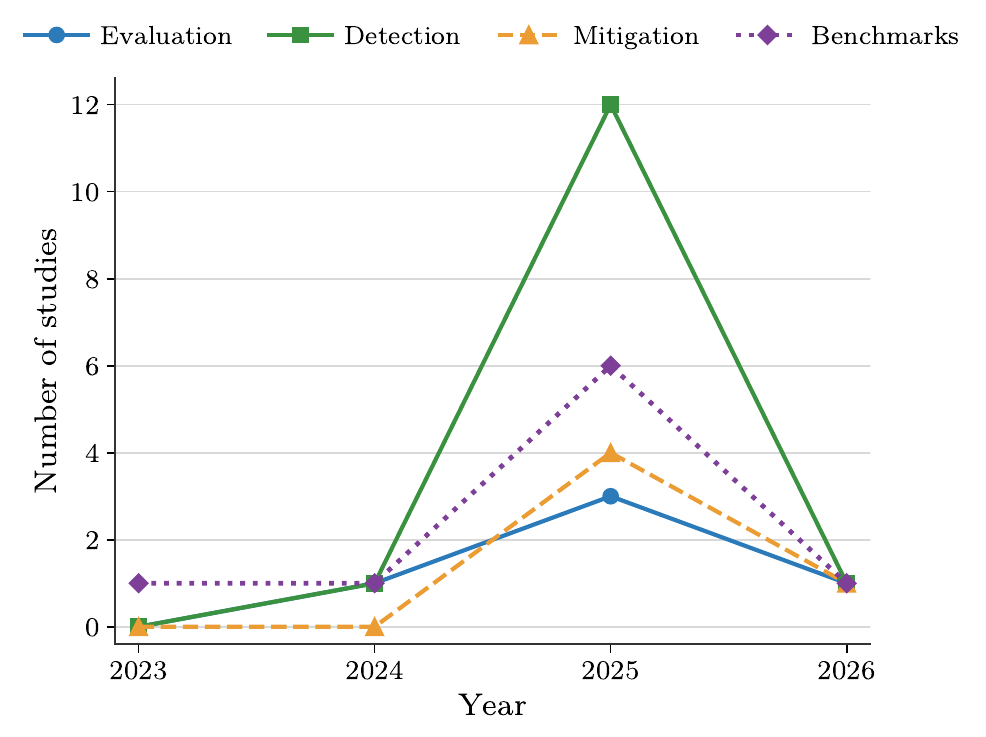}
    \caption{Arabic hallucination studies per year grouped by research direction.}
    \label{fig:trend}
\end{figure}

Figure~\ref{fig:trend} illustrates the evolution of Arabic hallucination research over time. The field is relatively recent, with the first benchmark appearing in 2023, followed by the first notable studies on hallucination evaluation and detection in 2024. Research activity increased substantially in 2025, when contributions emerged across all four research directions. This rapid growth was largely driven by the introduction of the IslamicEval2025~\cite{mubarak2025islamiceval} and Mu-Shroom~\cite{vazquez2025semeval} shared tasks, which encouraged the development of new datasets, evaluation methodologies, and detection systems. Hallucination mitigation also emerged as an active research direction in 2025 and has continued to gain momentum through 2026. Overall, these trends indicate that Arabic hallucination research is transitioning from the initial development of datasets and evaluation frameworks toward more comprehensive studies on detection, mitigation, and trustworthy Arabic LLMs.

\section{Arabic Hallucination Benchmarks and Evaluation}

Hallucination evaluation in LLM-generated Arabic text has evolved rapidly over the past few years, progressing from general factual correctness assessment to task-specific, fine-grained, and domain-aware evaluation frameworks. Early efforts primarily focused on measuring factual and linguistic correctness in open-domain Arabic text generation, whereas recent work has expanded to specialized domains such as Islamic question answering, fine-grained hallucination categorization, and large-scale benchmark construction. Alongside these evaluation frameworks, several benchmarks have been introduced to support research on hallucination evaluation, detection, and mitigation. Table~\ref{tab:benchmark} summarizes the existing Arabic hallucination benchmarks and categorizes them according to their primary use cases.

\textit{Halwasa \cite{mubarak2024halwasa}.} The authors evaluated hallucination in Arabic by building a human-annotated factuality benchmark and then analyzing the types of factual and linguistic failures produced by LLMs. The dataset was curated by sampling 1,000 random Arabic words from the SAMER readability lexicon, and prompting the LLMs to generate 10 factual Arabic sentences containing each word. After removing duplicates and keeping unique sentences, they ended up with 5 per word, totaling 10K sentences. Human annotation was used to evaluate the sentences against the following criteria: factual correctness and linguistic errors. The authors found that around 25\% of the generated sentences are factually incorrect. The main factual hallucination patterns were fabricated facts, including incorrect dates and fabricated named entities.

\textit{IslamicEval2025 \cite{mubarak2025islamiceval}.} The authors evaluated hallucination by prompting six LLMs to answer Islamic questions while explicitly citing Qur’anic verses and Hadiths. The models include ALLaM-7B-Instruct-Preview, Jais-13B, Llama-3.1-8B-instruct, Qwen3-8B, and fine-tuned versions of Gemma-2-9B. The authors found substantial hallucination in Islamic content across models, especially for Hadith citations. Using human annotation, the results revealed that Allam outperformed other models in generating Qur'anic verses, achieving a correctness score of 84.06\%, whereas the fine-tuned Gemma-2-9B with RAG outperformed in generating hadiths, achieving a correctness score of 63.17\%. 

\textit{AraHalluEval \cite{alansari2025arahallueval}.} The authors evaluated hallucination in Arabic by introducing a fine-grained human evaluation framework. They benchmarked Arabic, multilingual, and reasoning-based LLMs on two Arabic NLG tasks: generative QA and abstractive summarization. They sampled 300 test questions from the TyDiQA-GoldP-AR benchmark and asked each LLM to generate answers, resulting in 3,600 QA-hallucination-annotated samples. They also sampled 100 instances from the XLSUM dataset and prompted the LLMs to summarize each article, yielding 1,200 hallucination-annotated samples. Using multi-label human annotation, the authors report that Arabic models generally produce fewer hallucinations than multilingual models. Specifically, Allam consistently achieves lower hallucination rates and is often competitive with reasoning-based models. Moreover, the authors claim that the dominant errors in generative QAs are factual contradiction, followed by generic, value, and named-entity errors, which aligns with Halwasa \cite{mubarak2024halwasa}. On the other hand, the dominant errors in the abstractive summarization task shift to context inconsistency and fabrication, which means 
LLMs often introduce information not supported by the source document. The authors also evaluated LLMs with parallel Arabic vs English TruthfulQA questions. The results showed that hallucination rates are higher in Arabic outputs than English outputs.

\textit{Aftina \cite{mohammed2025aftina}.} The authors evaluated span-level hallucination in Arabic Islamic fatwa generation by testing three LLMs: Silma, AceGPT, and Gemini-1.5. Unlike other evaluation benchmarks \cite{mubarak2024halwasa,mubarak2025islamiceval,alansari2025arahallueval}, which used human annotation, Aftina used automatic metric-based evaluation against ground truth. They computed a hallucination score using a key-point contradiction metric. The generated answer is compared with a set of key points from the reference answer, and hallucination is measured as the proportion of key points that the model contradicts. The authors also reported F1-BERTScore, irrelevance, METEOR, BLEU, and completeness, which is the number of key points covered. The results showed that AceGPT achieved the best semantic match and coverage, with 64.92\% F1-BERTScore and 98.46\% completeness, but also exhibited a hallucination rate of 1.54\%. Silma had the lowest hallucination rate, 0.82\%, and the highest completeness, 99.18\%. However, it showed slightly lower semantic similarity than AceGPT, with an F1-BERTScore of 63.05\%. Gemini-1.5 demonstrated the poorest results, with the highest hallucination rate of 4.45\% and the lowest completeness of 95.55\%.

\textit{HalluScore \cite{alansari2026halluscore}.} The authors introduced HalluScore, a structured Arabic generative QA benchmark designed to evaluate hallucination across multiple reasoning difficulties, knowledge domains, historical contexts, and culturally grounded scenarios. The benchmark contains 827 human-curated QA pairs, each associated with verified ground-truth evidence, answer explanations, and multi-label metadata describing reasoning requirements, adversarial intent, historical relevance, cultural grounding, and domain knowledge. The authors benchmarked 17 Arabic, multilingual, and reasoning-based LLMs and manually annotated all generated responses as hallucinated, partially hallucinated, or non-hallucinated, resulting in 14,059 annotated samples. The results showed that reasoning-based LLMs consistently achieved the lowest hallucination rates, while Arabic LLMs generally outperformed multilingual models, aligning with the findings in AraHalluEval \cite{alansari2025arahallueval}. The analysis further revealed that questions involving historical knowledge, cultural context, adversarial phrasing, and complex reasoning were the most challenging across models. In addition, named entities and numerical facts were identified as the most frequent triggers of hallucinations, highlighting the need for more robust grounding and reasoning capabilities in Arabic LLMs.

\textit{HalluTruthQA \cite{bekhouche2026hallutruthqa}.}
The authors introduced HalluTruthQA, a fine-grained Arabic benchmark for evaluating hallucination in knowledge-intensive generative QA. The benchmark contains 4,000 expert-annotated QA instances covering four domains: Islamic knowledge, history, science, and geography. Unlike Arabic benchmarks that primarily provide response-level hallucination labels, HalluTruthQA evaluates hallucinations at multiple levels by providing binary hallucination labels, character-level erroneous spans, human-written explanations of the identified errors, and expert-verified reference answers. Each question is also associated with six candidate answers: one verified correct answer and five plausible distractors, enabling factual verification through multiple-choice evaluation. The benchmark therefore supports four complementary tasks: hallucination detection, span-level hallucination localization, hallucination explanation, and factual answer verification.

Beyond Arabic-only datasets, several multilingual benchmarks also include Arabic and have become important resources for cross-lingual hallucination research. \textit{Mu-SHROOM} \cite{vazquez2025semeval} provides fine-grained span-level hallucination annotations that are particularly useful for token- and span-level hallucination detection. \textit{HalluVerse} \cite{abdaljalil2025halluverse25} focuses on multilingual hallucination type classification, enabling comparative analyses of hallucination categories across languages. \textit{HalOmi} \cite{dale2023halomi} targets hallucination detection in machine translation through sentence- and token-level annotations across 18 languages, including Arabic. Finally, \textit{Poly-FEVER} \cite{zhang2025poly} is a large-scale multilingual factual verification benchmark that supports hallucination detection through factual claim classification.

\begin{table*}[t!]
\centering
\small
\caption{An Overview of Arabic Hallucination Benchmarks.}
\setlength{\tabcolsep}{5pt}
\renewcommand{\arraystretch}{1.2}
\resizebox{\linewidth}{!}{%
\begin{tabular}{l|c|c|ccc|c|c|c}
\hline
\textbf{Benchmark} & \textbf{Size} & \textbf{Lang.} & \multicolumn{3}{c|}{\textbf{Use Case}} & \textbf{Task} & \textbf{Input} & \textbf{Label} \\
\cmidrule{4-6}
& & & \textbf{Eval.} & \textbf{Det.} & \textbf{Mit.} & & & \\
\hline
Halwasa \cite{mubarak2024halwasa} & 10K & \multirow{6}{*}{AR} & \cmark & \cmark & & Factuality & Sent. & Class \\
IslamicEval \cite{mubarak2025islamiceval} & 1,506 & & \cmark & \cmark & \cmark & QA & Ques. & Ans. \\
AraHalluEval \cite{alansari2025arahallueval} & 3.6KQA 12KSumm & & \cmark & \cmark & & QA \& Summ & Ques. \& Psg. & Class \\
Aftina \cite{mohammed2025aftina} & 18K & & \cmark & & \cmark & QA & Ques. & Ans. \\
HalluScore \cite{alansari2026halluscore} & 14,059 & & \cmark & \cmark & \cmark & QA & Ques. & Ans. \\
HalluTruthQA \cite{bekhouche2026hallutruthqa} & 4K & & \cmark & \cmark & \cmark & QA & Ques. & Span \\
\hline
Mu-Shroom \cite{vazquez2025semeval} & $\sim$5.7K & \multirow{4}{*}{Multi.} & \cmark & \cmark & & Span-det. & Ques. & Span \\
HalluVerse \cite{abdaljalil2025halluverse25} & 3,116 & & \cmark & & & Type cls. & Sent. & Class \\
HalOmi \cite{dale2023halomi} & $\sim$3.5--4K & & \cmark & \cmark & & MT & Sent. & Class \\
Poly-FEVER \cite{zhang2025poly} & $\sim$77K & & \cmark & \cmark & & Factuality & Claim & Class \\
\hline
\end{tabular}
}
\label{tab:benchmark}

\end{table*}


\section{Hallucination Detection}
Hallucination detection aims to identify LLM-generated output that is unsupported by real-world factual information. Hallucination detection can be formulated at two main levels: sentence and span. Sentence-level hallucination detection determines whether an entire sentence or response is hallucinated, which is typically a binary classification task. In contrast, span-level hallucination detection localizes hallucinations more precisely by identifying the exact text spans that are hallucinated. In this survey, we categorize hallucination detection methods by the level at which they operate.

\subsubsection{Sentence-level Hallucination Detection}
Sentence-level hallucination detection in Arabic has been explored across both QA and machine translation, using several complementary detection approaches. Existing methods can be broadly characterized as \textit{grounding and attention-based detection}, which evaluates whether a generated response is supported by a provided context; \textit{LLM-based detection}, where an LLM acts as a judge to identify unsupported content; and \textit{embedding-based detection}, which measures the semantic similarity between generated text and its source. In Arabic QA, existing studies have primarily examined context-grounded responses in specialized domains, including financial documents and Qur'anic verses \cite{hasan2025attention,alghamdi2026evaluating}. Hasan et al. \cite{hasan2025attention} framed the problem as a response-level grounding decision. Given an Arabic financial query and a retrieved context, the model measures whether the generated answer is sufficiently aligned with the evidence. Specifically, attention is extracted from the MarBERT-based encoder while jointly encoding the query–context pair. Then, an attention-based alignment score is computed to quantify how strongly the model attends to the context tokens. A precision-aware dynamic threshold is applied to reject hallucinated outputs. To ensure that attention genuinely reflects grounding, the authors introduced dual-stage attention supervision during training. In the first stage, attention is explicitly guided to focus on the most relevant evidence spans in the retrieved context. In the second stage, a hallucination-aware objective reinforces the distinction between grounded and ungrounded generations, ensuring that hallucinated outputs receive low alignment scores. The proposed technique resulted in a hallucination detection rate of 87.63\%, a false alarm rate of 8.91\%, and a detection latency of 3.2 tokens. Similarly, Alghamdi et al.~\cite{alghamdi2026evaluating} studied hallucination in Arabic Qur'anic reading comprehension by evaluating GPT-4, LLaMA-3, and ALLaM on the QRCD benchmark. Beyond automatic evaluation metrics, the authors performed detailed manual analysis of response-level hallucinations and identified several recurring error patterns, including incorrect named entities, false ``not mentioned'' responses, quotation of entire verses instead of extracting the required answer span, incomplete entity extraction, and factual inconsistencies. Their findings highlight that current LLMs often struggle to ground generated responses in CA source passages, even when the relevant information is explicitly available.

In the Arabic machine translation task, Benkirane et al. \cite{benkirane2024machine} used the HalOmi benchmark. They used LLM-based judges for hallucination detection, in which models including GPT-4 variants, Claude, Command-R, Mistral, and Llama3-70B are prompted in zero-shot settings to determine whether the translation introduces content unrelated to the source. They also used embedding-based semantic similarity detectors, which flag hallucination by thresholding cosine similarity between source and translation representations in multilingual embedding spaces. The best performance for Arabic-to-English translation is achieved by SONAR multilingual sentence embeddings with an MCC score of 0.93. On the other hand, the best performance for English-to-Arabic translation is achieved by Mistral embeddings, with an MCC of 0.92. 

\subsubsection{Span-level Hallucination Detection}

Span-level hallucination detection aims to identify the specific portions of a generated response that contain hallucinated information rather than assigning a single hallucination label to the entire response. In Arabic, research in this direction has primarily been facilitated by benchmarks such as IslamicEval2025~\cite{mubarak2025islamiceval} and the multilingual Mu-SHROOM benchmark~\cite{vazquez2025semeval}. IslamicEval2025 focuses on verifying generated Qur'anic verses and Hadith spans, whereas Mu-SHROOM formulates hallucination detection as character-level span localization, where systems identify the character ranges corresponding to hallucinated content and may additionally assign hallucination probabilities. Across these benchmarks, existing Arabic span-level approaches can be broadly categorized into retrieval-, similarity-, self-consistency-, and learning-based detection techniques.

\paragraph{Retrieval-based Detection.}
Retrieval-based approaches identify hallucinations by grounding generated content against external evidence and determining whether individual claims or spans are supported by retrieved information~\cite{gao2023retrieval}. This represents one of the most commonly explored approaches for Arabic span-level hallucination detection, particularly when authoritative reference sources are available. Elkoumy et al.~\cite{elkoumy2025tce}, for example, adopted a retrieval-augmented verification framework for Islamic content, where relevant evidence is retrieved and subsequently provided to an LLM to determine whether a generated Qur'anic verse or Hadith span is authentic and correctly quoted. The approach achieved an accuracy of 89.82\%. Similarly, Al Adel et al.~\cite{al2025burhanai} developed a hierarchical evidence-verification pipeline combining exact and normalized matching, fuzzy similarity, and semantic retrieval. Retrieved evidence is subsequently evaluated by an LLM-based validator that determines whether each span is correct or hallucinated, achieving an accuracy of 88.60\%.

Retrieval has also been used for more general span localization. Huang et al.~\cite{huang2025ucsc} proposed a three-stage framework in which supporting evidence is first retrieved using either the original question or search queries generated from claims in the response. The retrieved information is then used through three alternative verification mechanisms: direct extraction of unsupported spans, knowledge-graph-based fact verification, or minimal-cost revision of the generated answer. In the latter approach, a reasoning LLM produces a minimally corrected version of the response, and the modified portions are considered potential hallucinations. Finally, detected content is aligned with the original response to obtain character-level spans. The authors further applied MiPROv2 to optimize prompts and few-shot demonstrations, obtaining an IoU of 0.6594. Abdallah and El-Beltagy~\cite{abdallah2025hallusearch} similarly combine claim decomposition, retrieval, and LLM-based verification. GPT-4o first decomposes a response into atomic, verifiable claims, then retrieves supporting evidence using Google Custom Search, with Wikipedia prioritized as a reference source. When retrieval fails, the system retries using extracted keywords and, as a final fallback, generates contextual information using GPT-4o. Each claim is then compared against the available evidence, and unsupported or contradictory substrings are mapped back to character-level spans. The approach achieved an IoU of 0.5362.

\paragraph{Similarity-based Detection.}
A second family of approaches identifies hallucinated spans by measuring lexical or semantic correspondence between generated content and trusted references. Unlike retrieval-based methods, the primary detection mechanism is the degree of match between the candidate span and the available evidence, rather than an explicit factual verification decision. Omayrah et al.~\cite{omayrah2025humain} employed a multi-stage matching strategy for verifying Qur'anic verses and Hadith. The method begins with exact substring matching and progressively applies longest common subsequence similarity and semantic re-ranking when exact correspondence cannot be established. This combination of lexical and semantic matching achieved an accuracy of 86.14\%.

\paragraph{Self-consistency-based Detection.}
Self-consistency approaches identify hallucinations by examining whether the information generated by an LLM remains consistent across multiple generations. Rather than relying exclusively on external evidence, these techniques use disagreement among generated responses as a signal of potential hallucination. Liu and Chen~\cite{liu2025ccnu} used DeepSeek-V3 to simulate multiple annotators by running the model 12 times with different expert roles. Each simulated annotator produces a revised response in which suspected hallucinated spans are marked. The annotators incorporate both parametric and non-parametric knowledge during factual verification, and their predictions are aggregated through voting to estimate the hallucination probability of each span. The approach achieved an IoU of 0.5995. Wastl et al. ~\cite{wastl2025uzh} instead compared an evaluated response against multiple alternative generations. These alternatives were produced either by the same underlying model, representing self-consistency, or by GPT-4o-mini, representing GPT-consistency. Tokens in the original response were aligned with tokens in the alternative generations using SimAlign with XLM-R, and a consistency score was calculated based on the alignment similarities. Tokens that fell below a calibrated threshold were classified as hallucinations and subsequently mapped to character-level spans. For Arabic, self-consistency and GPT-consistency achieved IoU scores of 36.4\% and 40.7\%, respectively. The results suggest that generation consistency can provide a useful hallucination signal, although its effectiveness is sensitive to factors such as the underlying model and threshold calibration.

\paragraph{Learning-based Detection.}
Learning-based approaches formulate span-level hallucination detection as a supervised prediction problem and train models to directly identify hallucinated portions of generated text. Because manually labeled span-level data are limited, several studies rely on synthetic supervision, multilingual transfer, or task reformulation to obtain sufficient training data. Mo et al.~\cite{mo2025team} formulated hallucination detection as token classification using multilingual pre-trained transformers. Since the available training data were unlabeled, approximately 2,000 synthetic labeled examples were generated per language using GPT-4o with few-shot and chain-of-thought prompting. Models were first trained on the synthetic data and subsequently fine-tuned on the smaller labeled development set. Adjacent tokens predicted as hallucinated were then combined into character-level spans. Their best XLM-R-based model achieved an IoU of 0.603. Pronk et al. ~\cite{pronk2025bluetoad} instead reformulated span detection as an extractive QA problem. GPT-4o-mini was first used to generate synthetic hallucination annotations for the unlabeled training data, after which encoder-only QA models were fine-tuned to extract hallucinated portions of the response. Their multilingual XLM-RoBERTa model achieved an IoU of 0.547.

Hailemariam et al. ~\cite{hailemariam2025lcteam} also employed XLM-RoBERTa but formulated the problem as token classification. The input and generated response were concatenated, and gold character-level hallucination spans were aligned with tokens through tokenizer offset mappings. To address limited labeled data, the authors introduced cross-lingual label transfer, in which labeled examples were translated into other languages with Opus-MT, and hallucination annotations were projected onto the translated outputs via semantic alignment with MiniLM embeddings. Token-level probabilities were subsequently thresholded and mapped back to character-level spans. The resulting system achieved an IoU of 0.5335. Another learning-oriented approach is LLM ensemble adjudication. Hika et al.~\cite{hikal2025msa} used one LLM to initially propose hallucinated spans and multiple LLMs to assess their hallucination likelihood through voting. The resulting predictions were subsequently mapped to the original response using fuzzy alignment. This ensemble approach achieved an IoU of 0.67, representing the strongest performance among the considered Mu-SHROOM approaches.

\begin{table*}[t]
\centering
\caption{Summary of Arabic hallucination detection approaches at the sentence and span levels. The \textbf{Results} column reports each method's best performance on Arabic.}
\label{tab:arabic_detection}
\small
\resizebox{\linewidth}{!}{%
\begin{tabular}{p{0.8cm} p{2.5cm} p{2.0cm} p{2.5cm} p{1.5cm} p{2.0cm} p{2.0cm}}
\toprule
\textbf{Ref} &
\textbf{Dataset} &
\textbf{Domain} &
\textbf{Technique} &
\textbf{Evidence} &
\textbf{Supervision} &
\textbf{Results} \\
\midrule

\multicolumn{7}{c}{\textbf{Sentence-level Detection}} \\
\midrule

\cite{hasan2025attention} &
Arabic Financial RAG Dataset &
Financial QA &
Attention-based grounding &
\cmark &
Supervised &
HDR 87.63\% \\

\cite{alghamdi2026evaluating} &
QRCD &
Qur'anic QA &
Manual analysis &
\cmark &
-- &
-- \\

\cite{benkirane2024machine} &
HalOmi &
MT &
LLM / Embedding similarity &
\xmark &
Zero-shot &
MCC 0.77 (AR$\rightarrow$EN); 0.43 (EN$\rightarrow$AR) \\

\midrule

\multicolumn{7}{c}{\textbf{Span-level Detection}} \\
\midrule
\cite{elkoumy2025tce} &
IslamicEval2025 &
Islamic &
Retrieval &
\cmark &
Few-shot &
Macro-F1 86.11\% \\

\cite{al2025burhanai} &
IslamicEval2025 &
Islamic &
Retrieval &
\cmark &
Prompt-based &
MAP@10 of 0.2807 \\

\cite{omayrah2025humain} &
IslamicEval2025 &
Islamic &
Similarity &
\cmark &
Rule-based &
Acc. 86.14\% \\

\cite{huang2025ucsc} &
Mu-SHROOM &
General QA &
Retrieval &
\cmark &
Prompt-based &
IoU 0.6594 \\

\cite{abdallah2025hallusearch} &
Mu-SHROOM &
General QA &
Retrieval &
\cmark &
Zero-shot &
IoU 0.5362 \\

\cite{liu2025ccnu} &
Mu-SHROOM &
General QA &
LLM ensemble &
\cmark &
Zero-shot &
IoU 0.5995 \\

\cite{wastl2025uzh} &
Mu-SHROOM &
General QA &
Self-consistency &
\xmark &
Unsupervised &
IoU 0.5253 \\

\cite{mo2025team} &
Mu-SHROOM &
General QA &
Learning &
\xmark &
Synthetic + supervised &
IoU 0.5804 \\

\cite{pronk2025bluetoad} &
Mu-SHROOM &
General QA &
Learning &
\xmark &
Synthetic + supervised &
IoU 0.547 \\

\cite{hailemariam2025lcteam} &
Mu-SHROOM &
General QA &
Learning &
\xmark &
Cross-lingual supervised &
IoU 0.5335 \\

\cite{hikal2025msa} &
Mu-SHROOM &
General QA &
LLM ensemble &
\xmark &
Prompt-based &
IoU 0.670 \\

\bottomrule
\end{tabular}
}
\end{table*}

\section{Hallucination Mitigation}
Hallucination mitigation aims to make an LLM's output more faithful and factual to verifiable knowledge rather than allowing the model to freely produce responses from its parametric knowledge. Accordingly, hallucination mitigation techniques seek to revise hallucinated outputs to deliver accurate responses. In Arabic, most of the proposed hallucination mitigation techniques adopt retrieval-based approaches as the backbone, often augmented with additional enhancements, such as domain-specific fine-tuning, improved retrieval and re-ranking, and evidence-aware verification mechanisms. Moreover, most of the approaches targeted mitigating hallucination in QA for specific domains, such as medicine and religion. In this survey, we categorize the LLM hallucination mitigation techniques  based on the targeted domains.

\textbf{Medical QA:} 
Omoush and Ghnemat \cite{omoush2025advancing} proposed an approach to mitigate Jais-13B hallucinations in Arabic medical QA. They fine-tuned the model with domain-specific QA and integrated it with RAG to ground answers in external medical evidence. According to their analysis, RAG mainly reduced errors related to incomplete answers and improved recall, which is critical in medical QA. The proposed approach improved the faithfulness of Jais-13B from 90.4\% to 97.6\%. Amer et al. \cite{amer2025egyhealth} mitigated hallucination in Arabic medical QA by improving the retrieval stage in the RAG pipeline. The proposed improvement ensures that the generated answers are grounded in highly relevant evidence rather than relying on the LLM’s parametric knowledge. The authors leveraged around 1 million Arabic medical QA pairs collected from healthcare resources, mainly integrating AHD with 808,472 QA pairs and MAQA Arabic with 273,174 QA pairs. They tested their proposed method on the MedArabiQ development set, which contains 400 samples derived from medical exams, lecture notes, and the AraMed (Altibbi) forum. Their RAG pipeline introduces three key enhancements: typo correction using a Gemma model, a fine-tuned AraBERT that predicts one of 20 medical specialties and filters retrieval to the top-5 predicted categories, and a re-ranking of retrieved candidates. With these retrieval-focused mitigation steps, the system improved answer faithfulness and relevance, achieving a BERTScore of 0.8620, outperforming a naïve RAG baseline 82.87\% on 100 mixed-format test questions.

\textbf{Islamic QA:} 
Hallucination mitigation in Arabic Islamic QA has primarily relied on grounding generation in authentic religious sources, typically through retrieval-based frameworks. The Aftina system \cite{mohammed2025aftina} addressed hallucination in Islamic fatwa generation by integrating LLMs with an advanced RAG pipeline enhanced with a flash re-ranker. The re-ranker improves the relevance of retrieved fatwa evidence and increases response stability. The authors compared three setup: LLM, LLM+RAG, and LLM+RAG+re-ranker, using a reliable fatwa dataset collected from Dar Alifta in Egypt. The dataset consists of 18,407 QA pairs across fasting, banking, and zakat topics. The results revealed that the RAG+re-ranker setting achieved the best performance across BERTScore and hallucination/completeness/irrelevance metrics.

In parallel, Bhatia et al. \cite{bhatia2026rag} moved beyond standard RAG to propose Agentic RAG for faithful Islamic QA. In this setup, the model performs structured tool calls for iterative evidence seeking  and revises answers before responding. This setup explicitly improves faithfulness and abstention under insufficient evidence. The results showed that retrieval improved correctness while agentic evidence seeking attained the largest gains. Qwen3-4B's accuracy increased from 21.85\% to 38.85\% with RAG and to 48.90\% using Agentic RAG. The best overall system, which is Fanar-2-27B with agentic-RAG, reached 57.30\% average accuracy under strict judge-based grading. Finally, El Ganadi et al. \cite{el2025generative} proposed EMAN for mitigating GPT hallucinations in Islamic texts by grounding answers in verified Hadith collections. The framework focused on API-based integration with Sahih al-Bukhari. EMAN compares zero-shot instruction prompting, few-shot learning, and embedding-based integration, where the model is anchored directly to a structured and authenticated Ahadith database. Their findings highlight that embedding-based grounding most effectively reduces hallucination and improves accuracy when answering religious queries from authoritative sources such as Sahih al-Bukhari.
\begin{table*}[t]
\centering
\caption{Summary of hallucination mitigation approaches for Arabic LLMs. T1 corresponds to Generator FT, T2 corresponds to Alignment, T3 corresponds to Retrieval, T4 corresponds to Re-ranking, and T5 corresponds to Agentic}
\label{tab:arabic_mitigation}
\resizebox{\linewidth}{!}{%
\begin{tabular}{p{0.7cm} p{1.6cm} p{2.2cm}
                p{0.6cm} p{0.6cm} p{0.6cm} p{0.6cm} p{0.6cm}
                p{3.6cm} p{2.2cm}}
\toprule
\textbf{Ref} &
\textbf{Domain} &
\textbf{Model(s)} &
\textbf{T1} &
\textbf{T2} &
\textbf{T3} &
\textbf{T4} &
\textbf{T5} &
\textbf{Knowledge Source} &
\textbf{Result} \\
\midrule
\cite{omoush2025advancing} &
Medical &
JAIS-13B &
\cmark &
&
\cmark &
&
&
Arabic Medical Q\&A &
Acc. 98.7\%; F1-score 97.6\% \\

\cite{amer2025egyhealth} &
Medical &
Llama-3.3-70B-Versatile &
&
&
\cmark &
\cmark &
&
AHD  + MAQA Arabic &
BERTScore 0.8620 \\

\cite{mohammed2025aftina} &
Islamic &
Silma, AceGPT, Gemini 1.5 &
&
&
\cmark &
\cmark &
&
Dar Al-Ifta fatwa corpus &
F1-BERTScore 70.40\%; Hallucination 40\% \\

\cite{bhatia2026rag} &
Islamic &
Fanar-1-9B, ALLaM-7B, Qwen3-4B-2507, Fanar-2-27B &
\cmark &
\cmark &
\cmark &
&
\cmark &
Qur'an corpus &
Acc. 57.30\% \\

\bottomrule
\end{tabular}
}
\end{table*}
\section{Open Issues and Future Directions}
Despite the limited number of approaches proposed so far for Arabic LLM hallucination, many challenges remain unsolved in evaluating, detecting, mitigating, and benchmarking Arabic hallucination in LLMs. This section categorizes these issues into four groups: evaluation, detection, mitigation, and benchmark limitations.

\subsection{Benchmark and Evaluation Limitations}
Overall, Arabic hallucination evaluation remains limited by the number of benchmarks, domain skew toward religious and medical content, lack of reasoning and multi-hop evaluation, high annotation cost, and limited coverage of dialectal Arabic.

\textbf{Narrow Task Coverage.} Most current Arabic hallucination studies focus on evaluating QA \cite{mubarak2025islamiceval,mohammed2025aftina,alansari2025arahallueval,alansari2026halluscore,bekhouche2026hallutruthqa}. Although AraHalluEval \cite{alansari2025arahallueval} evaluated hallucination in abstractive text summarization, the number of samples evaluated was limited, which limits the generalizability of reported hallucination trends across different LLMs. Future work should focus on broader Arabic NLG tasks, such as open-domain long-form generation, dialogue systems, and machine translation.

\textbf{Domain Skew.} Several evaluation studies are domain-specific, especially Islamic QA and fatwa \cite{mohammed2025aftina,mubarak2025islamiceval,bekhouche2026hallutruthqa}. Although these are important and highly impactful domains, their evaluation protocols are tightly tied to religious sources and correct citations. Therefore, conclusions may not generalize to open-domain Arabic QA. Moreover, Halwasa \cite{mubarak2024halwasa} uses controlled sentence generation with sampled words, which does not reflect real-world settings. Future work should extend the evaluation of Arabic hallucinations in diverse domains, such as news, education, law, finance, and science. The studies must also have a more realistic setting to improve the robustness and generalizability of evaluation outcomes.

\textbf{Lack of Arabic Reasoning and Multi-hop Hallucination Evaluation:}
Existing Arabic hallucination evaluation studies place limited emphasis on reasoning-intensive hallucinations, such as multi-hop failures and unsupported chain-of-thought rationalizations. Although several Arabic reasoning benchmarks have recently become publicly available \cite{arabic_reasoning_benchmarking,arabic_reasoning_instruct_qa,beetleware_arabic_reasoning_dataset_logic_2025}, systematic evaluation of LLMs, especially Arabic-focused models, on these datasets remains scarce. Future work should prioritize reasoning-aware hallucination evaluation and provide deeper error analysis that explains where and why models fail. This is to guide the development of more reliable Arabic reasoning-capable LLMs.

\textbf{Reliance on Human Annotation:} Most Arabic evaluation works rely on human annotation, which is costly and time-consuming \cite{alansari2025arahallueval,mubarak2024halwasa,mubarak2025islamiceval,alansari2026halluscore,bekhouche2026hallutruthqa}. This reliance limits benchmark sizes, reduces the frequency of benchmark updates, and restricts evaluation to a small set of LLMs and prompts. Aftina \cite{mohammed2025aftina} uses automatic metrics, including key-point contradiction, completeness, and BERTScore. However, these metrics are not perfect for hallucination evaluation \cite{maynez2020faithfulness,alansari2025large}. Lexical or semantic similarity metrics may reward fluent but unsupported generations, while contradiction-based scoring depends on the quality and coverage of extracted key points. Accordingly, future work should develop robust Arabic-specific hallucination evaluation metrics that better correlate with human judgments, capture fine-grained factuality and faithfulness errors, and support scalable evaluation across diverse tasks and domains.

\textbf{Lack of Dialectal Evaluation:} Current hallucination evaluation studies assume MSA outputs. AraHalluEval \cite{alansari2025arahallueval} highlights language sensitivity by translating the English TruthfulQA \cite{lin2022truthfulqa} benchmark to Arabic. The authors showed that hallucination rates can increase in Arabic outputs compared to English. This sensitivity is expected to be even more pronounced in dialectal settings, where spelling variation, informal expressions, code-switching, and limited high-quality resources can further degrade both retrieval and generation quality. Therefore, future work should explicitly evaluate hallucination in major Arabic dialects and develop dialect-aware benchmarks and evaluation protocols that better reflect real-world user interactions.

\subsection{Detection Limitations}
Overall, Arabic hallucination detection remains under-explored, with only a small number of Arabic-focused studies. Most progress comes from shared tasks \cite{mubarak2025islamiceval} rather than a broad research field of Arabic detection methods. As a result, detection techniques are not yet mature across Arabic tasks and domains.

\textbf{Domain Dependence.} Existing sentence-level detection work is limited to financial retrieval-based QA and machine translation. Similarly, span-level hallucination detection is limited to the IslamicEval \cite{mubarak2025islamiceval} shared task, which focuses on Qur’an/Hadith authenticity and Mu-Shroom. This domain reliance limits how well detection methods transfer to open-domain Arabic QA and other NLG tasks. Future work should conduct systematic cross-domain and cross-task evaluations to assess the generalization of Arabic hallucination detectors beyond their original application settings.

\textbf{Reliance on Retrieval-based Detection.} A large portion of Arabic hallucination detection approaches relies on retrieval-based techniques. However, retrieval-based detectors may incorrectly flag outputs as hallucinated when retrieval fails to surface relevant evidence, even if the generated statement is correct \cite{fan2024survey}. Another critical limitation is evidence conflict, which occurs when retrieved documents are incomplete, contradictory, or outdated \cite{xu2024knowledge}. In such cases, detectors may misclassify factual outputs as hallucinated when the model aligns with one evidence source over another, or falsely accept hallucinated outputs when retrieved passages contain misinformation. Therefore, future work should combine multiple approaches, such as uncertainty with retrieval, or learning with uncertainty, to improve the overall detection performance \cite{alansari2025large}. 

\textbf{Limited Detection of Reasoning Hallucinations.} Most Arabic hallucination detection methods focus on verifying surface-level factual claims, such as entities, dates, or citations. The proposed methods struggle to capture reasoning-based hallucinations. In particular, there is a lack of detectors for identifying Arabic multi-hop reasoning failures, causal and temporal inconsistencies, numerical errors, and logically invalid justifications that appear coherent. This limitation is amplified in Arabic due to the scarcity of reasoning-based hallucination benchmarks and the lack of systematic evaluation of detectors under logical and multi-step inference settings. Future work should develop reasoning-aware detection frameworks that incorporate structured claim decomposition, intermediate inference verification, and evaluation protocols tailored to Arabic multi-hop reasoning.

\textbf{High Cost and Instability of LLM-based Detectors.} Many strong detection pipelines rely on LLM-as-a-judge components for claim decomposition, evidence verification, and span adjudication, which increases inference cost and latency. LLM-based detection requires substantial labeled data for training, and detectors trained on specific tasks or hallucination definitions may not generalize well to unseen hallucination types and domains \cite{alansari2025large}. This instability is particularly problematic in Arabic, where variations in phrasing, dialect, and orthography can significantly affect judge behavior and evidence matching. Future work should explore cost-efficient and stable alternatives, such as lightweight learned detectors, calibration-based uncertainty signals, and hybrid pipelines that selectively invoke LLM judges only for ambiguous cases.

\subsection{Mitigation Limitations}
Overall, Arabic hallucination mitigation techniques remain constrained by heavy reliance on retrieval-based mitigation techniques, limited coverage of NLG tasks, high inference cost, and the lack of scalable evaluation protocols across Arabic LLMs and dialectal robustness.

\textbf{Reliance on Retrieval-based Mitigation.} Most Arabic mitigation methods use RAG as the backbone, which means that mitigation success depends heavily on the availability and quality of Arabic knowledge sources and retrieval accuracy. Even in more advanced setups such as Agentic RAG \cite{bhatia2026rag}, the model remains fundamentally retrieval-dependent, as it iteratively issues tool calls to collect supporting evidence before producing the final answer. While this iterative evidence-seeking can improve faithfulness compared to standard RAG, it also amplifies retrieval failure modes \cite{li2025mitigating}. If the evidence corpus is incomplete, low quality, contradictory, or biased, the agent may repeatedly retrieve irrelevant or misleading content and still generate confident but incorrect answers \cite{li2025mitigating}. Future work should investigate retrieval-free mitigation techniques that do not require external knowledge, including decoding-time constraints, self-verification, and self-correction strategies.

\textbf{Limited Scope Beyond QA and Domain-specific Settings.} Existing Arabic hallucination mitigation techniques are largely restricted to QA settings and domain-specific applications, particularly medical and Islamic QA. As a result, mitigation techniques are rarely evaluated on broader Arabic NLG tasks such as long-form generation, dialogue systems, abstractive summarization, or machine translation. This narrow focus limits the applicability of proposed methods to real-world Arabic assistants, where outputs often span diverse tasks and domains. Future work should extend hallucination mitigation to a broader range of Arabic NLG tasks and evaluate the effectiveness of mitigation under realistic interactive settings.

\textbf{High Cost and Latency.} Many mitigation pipelines leads to substantial computational overhead. This is intensified when RAG is integrated with complex enhancement methods \cite{zhao2026retrieval}. Future work should prioritize lightweight mitigation strategies and develop cost-aware pipelines that dynamically invoke expensive verification only for uncertain or high-risk cases.

\textbf{Limited Generalization Across Arabic Models.} Current Arabic mitigation methods are often developed and validated on specific LLMs and infrastructure, such as JAIS  or selected multilingual models, which makes it unclear whether the reported improvements generalize across other Arabic-centric and multilingual LLMs. Differences in pretraining data, dialect coverage, instruction tuning, and tokenization can lead to inconsistent mitigation gains across models \cite{islam2025much,kanjirangat2025tokenization}. Future work should conduct systematic cross-model evaluations and design model-agnostic, robust mitigation techniques that are stable across Arabic model families and variations in prompting and decoding settings.

\section{Conclusion}

This survey presents the first comprehensive review of hallucination research focused on Arabic text generation using LLMs. It covers hallucination definitions and examples in Arabic NLG, evaluation studies, detection and mitigation techniques, and the currently available benchmarks. Our analysis shows that Arabic hallucination research remains limited in scale and breadth, with most existing efforts concentrated on domain-specific QA, particularly Islamic and medical content. Across evaluation studies, the dominant methodology for evaluating hallucination is human annotation. Most evaluations emphasize factual correctness, and in religious settings, citation authenticity. We also find that reasoning-based hallucinations, such as multi-hop failures, remain under-evaluated. In detection, progress has been driven primarily by shared-task benchmarks, including IslamicEval2025 and Mu-SHROOM. The strongest frameworks typically rely on retrieval-based pipelines or LLM-as-a-judge components. Nevertheless, such techniques introduce concerns about cost, stability, and generalization across domains. For mitigation, the literature is dominated by RAG, which can reduce hallucination but also inherits retrieval failure modes when Arabic evidence is incomplete, contradictory, or low-quality. Finally, we found that Arabic benchmarks remain few, often small-scale, and skewed toward specific domains, with limited support for large-scale open-domain QA, summarization, and dialectal Arabic. This restricts robust cross-task and cross-model evaluation. Overall, the survey highlights an urgent need for broader benchmarks, reasoning-aware evaluation, dialect-inclusive resources, cost-efficient, and generalizable detection and mitigation techniques to advance trustworthy Arabic LLM generation.

\section*{Acknowledgments}
The authors gratefully acknowledge King Fahd University of Petroleum and Minerals (KFUPM) for supporting this research.

\bibliographystyle{plainnat}
\bibliography{references}

\end{document}